\documentclass[11pt]{article}

\usepackage[final]{acl}

\usepackage{times}
\usepackage{latexsym}

\usepackage{amsmath}
\usepackage{amssymb}

\usepackage{booktabs}
\usepackage{multirow}
\usepackage{tabularx}
\newcolumntype{C}{>{\centering\arraybackslash}X}
\usepackage[table]{xcolor}

\usepackage[T1]{fontenc}

\usepackage[utf8]{inputenc}

\usepackage{microtype}

\usepackage{inconsolata}

\usepackage{graphicx}

\usepackage{xcolor}

\newif\ifcamerachanges
\camerachangestrue   

\title{Variable-size Discovery and Representation of Atomic Propositions}

\author{Francesco Ortame$\mathbf{^1}$ \and Roberto Navigli$^\mathbf{1,2}$  \vspace{10pt}\\
  $^1$Sapienza NLP Group, Sapienza University of Rome \quad $^2$Babelscape, Italy\\
  \texttt{\{ortame, navigli\}@diag.uniroma1.it}}

\begin{document}
\maketitle

\begin{abstract}
Sentence embeddings represent meaning as a single fixed-size vector, regardless of the complexity of the input sentence. This design compresses all propositional structure into a single point, losing part of the internal structure of the sentence in the process. To address this, we introduce Atomic Proposition Embeddings (APE) to dynamically discover and encode atomic propositions in sentences as variable-size bags of vectors. We use a slot mechanism, inspired by object detection in computer vision, over an encoder backbone. APE is trained on a proposition-decomposed version of WikiSplit, and matches or outperforms sentence encoders up to 15$\times$ its size on \textsc{PAWS-Wiki} and \textsc{SNLI} with no task-specific fine-tuning, using proposition-level scoring rules at inference time. We further introduce \textsc{PropSearch}, a retrieval benchmark for proposition-level embeddings in which models must retrieve source sentences given atomic propositions. APE leads on \textsc{PropSearch} over proposition-level alternatives, with its advantage growing with sentence complexity. Ablations confirm the gains are architectural rather than data-driven and that APE can generalize over its training signal. 
We release our code, data and models for research purposes at \url{https://github.com/SapienzaNLP/APE}.
\end{abstract}

\section{Introduction}

Consider the sentences \textit{Humans developed complex social hierarchies early in their evolutionary history, but also some other apes have them} and \textit{Some apes have sophisticated social structures}. These sentences are related but not equivalent: the first expresses multiple propositions, while the second expresses a clear atomic proposition. A sentence embedding model assigns both a fixed-size vector of identical dimensionality, collapsing all propositional content into a single point in space \citep{reimers-gurevych-2019-sentence}. This is a structural limitation, since sentence embeddings fail to reflect the internal propositional complexity of their input \citep{chen-etal-2024-sub, xu-etal-2025-dense}.
\begin{figure}[t!]
    \centering
    \includegraphics[width=0.9\linewidth]{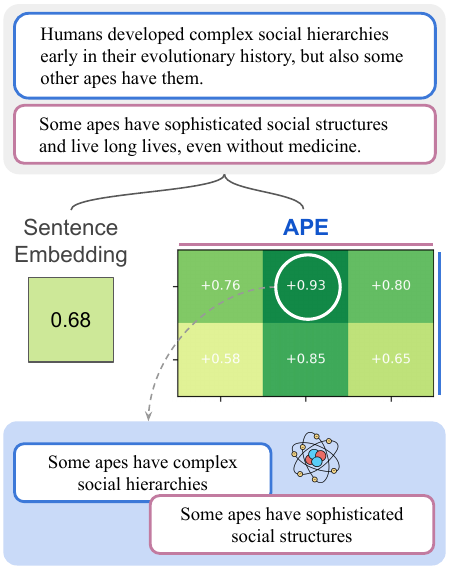}
    \caption{APE represents each sentence as a bag of proposition embeddings. The similarity matrix reveals proposition-level similarities, interpretable via proposition seeding (Section~\ref{subsec:prop-seed}). A fixed-size sentence embedding, instead, collapses similarity into a single score.}
    \label{fig:ape-lead}
\end{figure}

Prior work has addressed this by learning sub-sentence representations \citep{chen-etal-2024-sub}, with one embedding per proposition span, but this approach relies on separate generative models and token masking to extract spans before encoding, decoupling discovery from representation. The encoder thus never learns what a proposition \textit{is}, just how to optimize span representations.

To address this gap, we introduce \textbf{Atomic Proposition Embeddings (APE)}, a sentence representation paradigm that jointly learns to discover and represent propositions as a variable-size bag of embeddings. Given a sentence, APE produces one dense vector per identified atomic proposition (Figure~\ref{fig:ape-lead}). Built on a pretrained encoder, APE uses a set-prediction paradigm inspired by the DEtection TRansformer (DETR) \citep{detr-2020}, in which learnable slot queries attend over token representations, each converging toward an atomic proposition; an activity head then determines which slots are active. APE is trained via knowledge distillation on proposition-decomposed, coreference-resolved data, and at inference time sentence pairs are compared using proposition-level scoring rules over the resulting matrix without task-specific fine-tuning.

APE matches or outperforms models up to $15\times$ its size on \textsc{PAWS-Wiki} \citep{zhang-etal-2019-paws} and \textsc{SNLI} \citep{bowman-etal-2015-large}. To directly assess decomposition quality, we introduce \textbf{\textsc{PropSearch}}, a proposition retrieval benchmark that evaluates how well a model retrieves source sentences from their atomic propositions at varying complexity levels. APE leads consistently over other proposition-level models, and is competitive with large instruction-tuned embedding models, especially as complexity increases.

Our main contributions are:
\begin{itemize}
    \item \textbf{APE}, a new sentence representation paradigm that dynamically discovers and represents atomic propositions as a variable-size bag of vectors via a DETR-inspired slot mechanism trained on proposition-decomposed data.
    \item \textbf{Proposition-level scoring rules} operating directly on the proposition matrix, enabling symmetric and asymmetric zero-shot comparison.
    \item \textbf{\textsc{PropSearch}}, a retrieval benchmark for evaluating proposition-level embedding models stratified by propositional complexity.
\end{itemize}

\section{Related Work}
\label{sec:background}

APE sits at the intersection of three research areas: sentence representation learning, proposition-level semantics, and variable-size set prediction.

\paragraph{Sentence embeddings} Neural approaches to sentence-level representation include InferSent \citep{conneau-etal-2017-supervised}, the Universal Sentence Encoder \citep{cer-etal-2018-universal}, and Sentence-BERT \citep{reimers-gurevych-2019-sentence}; the latter adapted siamese networks with NLI supervision to produce semantically meaningful fixed-size embeddings. Contrastive learning significantly advanced the field, with SimCSE \citep{gao-etal-2021-simcse} demonstrating that dropout-based augmentation suffices for strong unsupervised representations.

Subsequent work introduced large-scale models trained on diverse retrieval and similarity objectives, including E5 \citep{wang2022text}, GTE \citep{li2023towards} and BGE \citep{bge_embedding}, as well as embedding models derived from large generative backbones, such as Qwen3-Embedding \cite{zhang2025qwen3} and EmbeddingGemma \cite{vera2025embeddinggemma}. Despite continuous improvements in quality, all of these models share a fundamental design choice: a sentence, regardless of its propositional complexity, is mapped to a single fixed-size vector.

Multi-vector retrieval models partially address the fixed-size limitation by keeping the representation at one embedding per token to enable token-level late interaction \cite{colbert-2020, jha2024jina}. However, token-level representations correspond to very fine-grained units,  reflecting positional, lexical or syntactic structure more than propositional content, and the number of vectors scales with token count rather than meaning.

\paragraph{Proposition-level representations} The idea of decomposing a sentence into propositional units has deep roots in NLP, from early work on semantic role labeling \citep{palmer2011semantic} and PropBank \citep{palmer-etal-2005-proposition} to graph-based meaning representations such as AMR \cite{banarescu2013abstract}. These approaches produce discrete symbolic structures rather than learned dense representations.

More recently, \citet{rudinger-etal-2017-skip} proposed Skip-Prop vectors with a Skip-Thought-style sequence-to-sequence objective \cite{NIPS2015_f442d33f}, learning one embedding per proposition over externally pre-segmented spans, evaluated only qualitatively.

Similar in nature to Skip-Prop, though more closely related to our work, is the Sub-Sentence Encoder (SSE), which produces proposition-level embeddings by span-pooling token representations over boundaries identified by an external large generative model \citep{chen-etal-2024-sub}. Proposition discovery and representation are thus handled by two separate models with no shared objective: the encoder learns to represent spans, but never learns what makes a span propositional. APE instead jointly learns to discover and represent propositions through a slot mechanism trained end-to-end on proposition-decomposed supervision, producing a variable number of embeddings that scales with propositional complexity, with no dependency on external models.

More broadly, atomic propositions have emerged as a useful unit of analysis in several NLP applications, including fine-grained factuality evaluation \citep{min-etal-2023-factscore, scire-etal-2026-truth}, atomic claim verification \citep{zheng2025fact} and fact-checking \citep{cen2026atomeval}, demonstrating that proposition-level decomposition captures meaningful semantic structure beyond what sentence-level representations expose. However, none of this work produces learned dense embeddings at the propositional level, as proposition decomposition is used as a processing step rather than as a representational paradigm.

\paragraph{Variable-size set prediction} APE's architecture draws on the set prediction paradigm introduced by DETR \citep{detr-2020}, which frames object detection as direct set prediction using a transformer encoder-decoder with learned object queries and a Hungarian matching loss. Slot attention \cite{locatelloslot2020} similarly uses a competitive iterative attention mechanism to bind latent slot vectors to distinct entities, demonstrating that learned slots can discover compositional structure without explicit supervision. APE applies a similar order-invariant set prediction paradigm to semantic representation learning: slot queries attend over token representations to discover and encode propositions, supervised via Hungarian matching against proposition targets. To the best of our knowledge, APE is the first text representation model to apply DETR-inspired set prediction to the dynamic discovery and encoding of propositions.

\begin{figure*}[t!]
    \centering
    \includegraphics[width=0.85\linewidth]{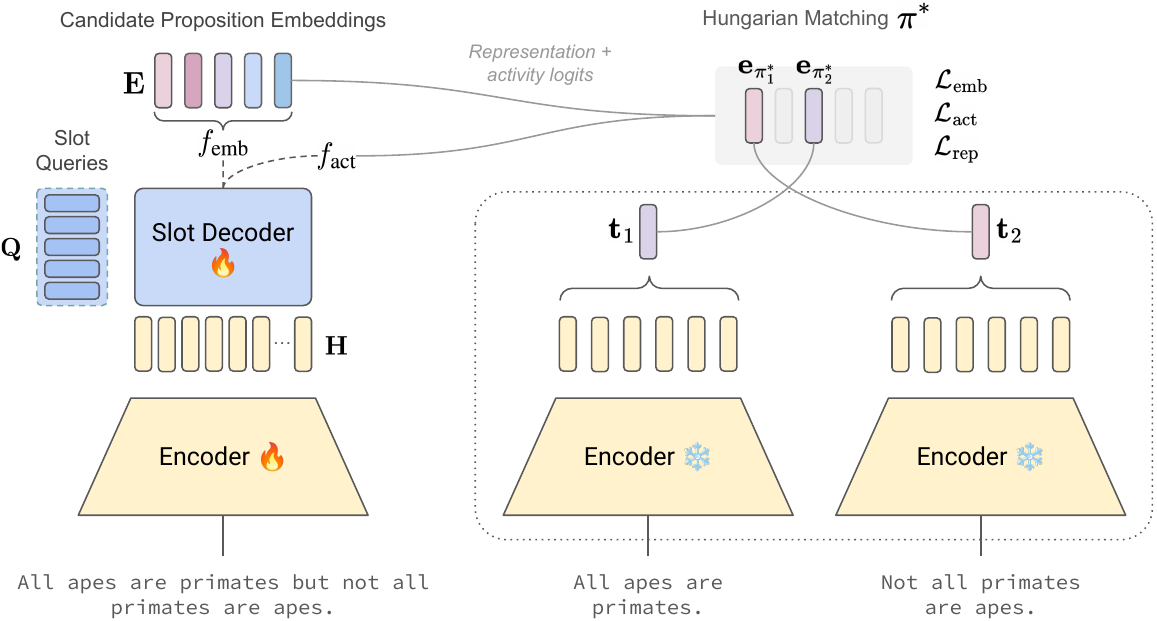}
    \caption{APE architecture and training objective.}
    \label{fig:ape_training}
\end{figure*}

\section{Methodology}

The goal of APE is to map a sentence to a variable-size set of proposition embeddings.
Figure~\ref{fig:ape_training} illustrates the full architecture and training objective.

\subsection{APE Architecture}
\label{subsec:arch}

APE consists of a pretrained transformer encoder and a slot-based transformer decoder. Given an input sentence, the backbone encoder produces a sequence of contextualized token representations $\mathbf{H}\in\mathbb{R}^{L\times D}$, where $L$ is the sequence length and $D$ is the hidden dimension.

A set of $N$ learnable slot queries $\mathbf{Q}\in\mathbb{R}^{N\times D}$ attend over $\mathbf{H}$ in the transformer decoder via cross-attention. The decoder is a stack of $M$ pre-norm Transformer decoder layers~\citep{NIPS2017_3f5ee243}. Slot representations are initialized as $\mathbf{Z}^{(0)}=\mathbf{Q}$, and updated at each layer $l=1,\dots,M$ by
\begin{align*}
    \hat{\mathbf{Z}}^{(l)} &= \mathbf{Z}^{(l-1)} + \mathrm{MHSA}\left(\mathrm{LN}(\mathbf{Z}^{(l-1)})\right), \\
    \tilde{\mathbf{Z}}^{(l)} &= \hat{\mathbf{Z}}^{(l)} + \mathrm{MHCA}\left(\mathrm{LN}(\hat{\mathbf{Z}}^{(l)}),\, \mathbf{H},\, \mathbf{H}\right), \\
    \mathbf{Z}^{(l)} &= \tilde{\mathbf{Z}}^{(l)} + \mathrm{FFN}\left(\mathrm{LN}(\tilde{\mathbf{Z}}^{(l)})\right),
\end{align*}
where $\mathrm{MHSA}$ is multi-head self-attention among the $N$ slots and $\mathrm{MHCA}$ is multi-head cross-attention with the slot states as queries and $\mathbf{H}$ as keys/values. The final slot representations are $\mathbf{Z}=\mathrm{LN}\left(\mathbf{Z}^{(M)}\right)$.

Then, each decoded slot representation is projected through two heads: an \textit{embedding} head $f_{\text{emb}}:\mathbb{R}^D\to\mathbb{R}^D$ that produces a candidate proposition embedding $\mathbf{e}_i\in\mathbb{R}^D$, and an \textit{activity} head $f_{\text{act}}: \mathbb{R}^D\to\mathbb{R}$ that produces a logit $a_i\in\mathbb{R}$ to measure how active slot $i$ is. The activity logits $\mathbf{a}=(a_1, \dots, a_N)$ thus determine the activity level of candidate embeddings $\mathbf{E}=(\mathbf{e}_1, \dots, \mathbf{e}_N)$.

At inference time, slot $i$ is considered active and embedding $\mathbf{e}_i$ is returned if $\sigma(a_i)>\tau$, where $\tau$ is the activity threshold. The $\hat{N}\leq N$ active embeddings $\hat{\mathbf{E}}$, where $\hat{\mathbf{E}}=\{ \mathbf{e}_i: \sigma(a_i) > \tau \}$, constitute the bag of proposition embeddings for the input sentence. This is the mechanism that gives APE its variable-size output.

\subsection{Training objective}

APE is trained to decompose a sentence into atomic proposition embeddings by supervision from a dataset of $(\text{sentence}, \{ \text{prop}_1, \dots, \text{prop}_K \})$ pairs (Section~\ref{subsec:train-data}). The training objective encourages each active slot to converge toward a distinct proposition, while inactive slots are suppressed.

Training proceeds via knowledge distillation from a frozen copy of the backbone encoder, which serves as the \textit{teacher}. Each ground-truth proposition is encoded independently using mean pooling over its token representations, producing a set of $K$ target embeddings $\mathbf{T}=\{\mathbf{t}_1, \dots, \mathbf{t}_K\}$, where $K \leq N$ varies per sentence. The objective combines three losses.

\paragraph{Embedding loss $\mathcal{L}_{\text{emb}}$} Slot embeddings are matched to target embeddings via the Hungarian algorithm \citep{kuhn1955hungarian} on the cosine distance matrix, yielding optimal assignment $\pi^*$ of slots to targets. The embedding loss is the mean cosine distance over matched pairs:
\begin{align*}
    \mathcal{L}_{\text{emb}}=\frac{1}{K}\sum_{k=1}^K\left( 1 -  \frac{\mathbf{e}_{\pi^*_k}\cdot \mathbf{t}_k}{\Vert \mathbf{e}_{\pi^*_k} \Vert \Vert \mathbf{t}_k \Vert} \right),
\end{align*}

\noindent where $\mathbf{e}_{\pi^*_k}$ is the embedding assigned to target $\mathbf{t}_k$.

\paragraph{Activity loss $\mathcal{L}_{\text{act}}$} A binary cross-entropy loss supervises the activity head, with matched slots assigned a target of 1 and unmatched slots a target of 0:

{\small
\begin{align*}
    \mathcal{L}_{\text{act}}=-\frac{1}{N}\sum_{i=1}^N \left( y_i\log\sigma(a_i) + (1-y_i)\log(1-\sigma(a_i)) \right) 
\end{align*}
}

\noindent where $y_i=1$ if slot $i$ is matched by $\pi^*$, and $y_i=0$ otherwise.

\paragraph{Slot repulsion loss $\mathcal{L}_{\text{rep}}$} To discourage active slots from collapsing to similar representations and to provide a clearer separation between active and inactive slots,  we penalize cosine similarity between pairs where at least one slot is active:
\begin{align*}
    \mathcal{L}_{\text{rep}}=\frac{1}{|\mathcal{P}|}\sum_{(i,j)\in\mathcal{P}}\max \left( 0, \frac{\mathbf{e}_i \cdot \mathbf{e}_j}{\Vert \mathbf{e}_i\Vert \Vert \mathbf{e}_j \Vert} \right),
\end{align*}
with $\mathcal{P}=\{ (i,j):i < j,\, \sigma(a_i)>\tau \vee \sigma(a_j) > \tau \}$.\\

\noindent Then, the total APE loss is:
\begin{align*}
    \mathcal{L}_{\text{APE}}=\lambda_{\text{emb}}\mathcal{L}_{\text{emb}} + \lambda_{\text{act}}\mathcal{L}_{\text{act}} +\lambda_{\text{rep}}\mathcal{L}_{\text{rep}}
\end{align*}

\subsection{Training data}
\label{subsec:train-data}
APE is trained on a proposition-decomposed version of WikiSplit \citep{botha-etal-2018-learning}, where each sentence has been decomposed into atomic, coreference-resolved propositions using gpt-oss-120b 
\citep{openai2025gptoss120bgptoss20bmodel}, discarding connectives and discourse markers (Appendix~\ref{apx:train-data}). While more fine-grained variants of WikiSplit exist \citep{tsukagoshi-etal-2024-WikiSplit}, their splits are not self-contained; we instead prompt the LLM to produce independent, coreference-resolved propositions. We filter the resulting dataset with an NLI cross-encoder (nli-deberta-v3-large; \citealp{reimers-gurevych-2019-sentence, he2021debertav3}), retaining only examples where all propositions are entailed by the original sentence; this removes $10.34\%$ of examples, leaving $890{,}584$ multi-proposition pairs. We further augment the dataset with singleton examples to ensure robustness to single-proposition sentences, yielding $910{,}584$ training examples in total. We keep a held-out set of $5{,}000$ pairs for post-training activities. More details about training set creation and validation can be found in Appendix~\ref{apx:train-data}.

\subsection{Inference and Scoring}
\label{subsec:inf-and-score}

Given two sentences with $m$ and $n$ active proposition embeddings denoted, respectively, as $\hat{\mathbf{E}}^{(1)}$ and $\hat{\mathbf{E}}^{(2)}$, APE computes a scalar similarity score by aggregating over the $m\times n$ pairwise cosine similarity matrix. We define three scoring rules based on the cosine similarity between two proposition embeddings $s(\mathbf{e},\mathbf{e}')=\frac{\mathbf{e}\cdot\mathbf{e}'}{\Vert\mathbf{e}\Vert\Vert\mathbf{e}'\Vert}$.

\paragraph{Hungarian Average (HA)} Assume without loss of generality that $m \leq n$. HA first applies the Hungarian algorithm to find the optimal one-to-one assignment $\pi^*=\arg\max_\pi \sum_i^m s\left(\mathbf{e}^{(1)}_i, \mathbf{e}^{(2)}_{\pi(i)}\right)$ from $\hat{\mathbf{E}}^{(1)}$ into $\hat{\mathbf{E}}^{(2)}$, matching each of the $m$ elements of $\hat{\mathbf{E}}^{(1)}$ to a distinct element of $\hat{\mathbf{E}}^{(2)}$. HA then averages the similarities of the $m$ matched pairs, leaving the $m-n$ unmatched elements of $\hat{\mathbf{E}}^{(2)}$ unscored:
\begin{align*}
    \text{HA} = \frac{\sum_{i=1}^{m}s\left(\mathbf{e}^{(1)}_i, \mathbf{e}^{(2)}_{\pi^*(i)}\right)}{m}
\end{align*}
HA is symmetric and suited for tasks where both sentences are peers.

\paragraph{Maximum Similarity (MaxSim)} Adapted from the MaxSim operator in ColBERT 
\citep{colbert-2020} to proposition-level matching, MaxSim averages both directions of best-match similarities:
\begin{equation*}
  \resizebox{\columnwidth}{!}{$\displaystyle \text{MaxSim} = \frac{1}{2}\left(
    \frac{1}{m}\sum_{i=1}^{m}\max_{j} s_{ij} +
    \frac{1}{n}\sum_{j=1}^{n}\max_{i}\, s_{ij}
    \right),$}
\end{equation*}
where $s_{ij}=s\left(\mathbf{e}_i^{(1)}, \mathbf{e}_j^{(2)}\right)$. MaxSim is symmetric but does not enforce one-to-one assignments, making it less strict than HA.

\paragraph{Hypothesis-to-Premise (H2P)} An asymmetric scoring rule that returns the worst best-match of hypothesis propositions against the premise:
\begin{align*}
    \text{H2P}\left(\hat{\mathbf{E}}^{(1)},\hat{\mathbf{E}}^{(2)}\right)=\min_{j\in[n]}\max_{i\in[m]}\, s \left( \mathbf{e}_i^{(1)}, \mathbf{e}_j^{(2)} \right)
\end{align*}
where $\hat{\mathbf{E}}^{(1)}$ is the premise and $\hat{\mathbf{E}}^{(2)}$ the hypothesis \citep{tang-etal-2024-minicheck, huang2025decmetrics}. The score is low if any hypothesis proposition lacks a counterpart in the premise, making H2P sensitive to propositional coverage and suited for entailment detection and proposition-level retrieval.

\section{PropSearch}
\label{subsec:propsearch}

To assess the quality of proposition embeddings produced by decomposition models, we introduce \textsc{PropSearch}: given a set of atomic propositions sampled from source sentences, the task is to retrieve the originating sentence for each proposition. Unlike standard sentence retrieval benchmarks, this directly evaluates whether a model captures propositional content at the atomic level.

\textsc{PropSearch} comprises $13{,}020$ source sentences with $36{,}337$ atomic query propositions drawn from scientific abstracts \citep{clement2019arxiv} to test out-of-distribution generalization. Sentences vary in propositional complexity to enable fine-grained analysis as sentence complexity increases. Propositions are extracted using Claude Sonnet 4.6 \citep{anthropic_claude_sonnet_46_2026}, deliberately distinct from the training annotation pipeline to avoid annotation bias. Moreover, $300{,}000$ sentences are added as confounds to the corpus. Such sentences do not have any corresponding query propositions. Details about the benchmark, including the full validation pipeline, can be found in Appendix~\ref{apx:propsearch}.

\section{Experimental Design}
\label{sec:exp-design}

\subsection{Setup}
\label{subsec:setup}
For the main implementation of APE, we use $N=8$ slots, which exceeds the maximum number of propositions per sentence seen during training, providing slack capacity for optimization. As the backbone, we choose BGE-small-en-v1.5 \cite{bge_embedding}, which achieves competitive sentence embedding quality on MTEB \citep{muennighoff2023mteb} at only 33M parameters. Although BGE models are optimized for CLS pooling, we find that mean pooling yields better results, consistent with slot attention's use of weighted averages over token embeddings. We experiment with alternative encoders in Appendix~\ref{apx:alternative-backbones}. APE comprises 3 decoder layers with 8 attention heads each, adding around 7M parameters on top of the backbone for a total of 40M. We limit training to sentences with at most 5 propositions ($83$\% of the training data), and experiment with scaling this number in Appendix~\ref{apx:scale-ape}. Full hyperparameters can be found in Appendix~\ref{apx:hyperparameters}. For the loss, we set $\lambda_{\text{emb}}=\lambda_{\text{act}}=1$ and $\lambda_{\text{rep}}=0.1$.

\subsection{Evaluation}
\label{subsec:evaluation}

We evaluate APE zero-shot against several baselines and across tasks to assess proposition embedding quality.

\paragraph{Baselines} We compare APE against sentence embedding models and Sub-Sentence Encoder (SSE) variants\footnote{As anticipated in Section~\ref{sec:background}, SSE relies on an external T5-large generative model (770M parameters) to extract propositions to map to token spans.} (Table~\ref{tab:baselines}): BGE models of all sizes \citep{bge_embedding}, GTE-large \citep{li2023towards}, EmbeddingGemma \citep{vera2025embeddinggemma}, and Qwen3-Embedding \citep{zhang2025qwen3}. The latter two are instruction-tuned, producing task-dependent representations; we evaluate them with task-specific instructions (Appendix~\ref{apx:embedding-instructions}), which makes them a distinct comparison class from APE and other models that use a single representation\footnote{Or at most two, as some models (including BGE) prepend a \textit{``query:''} prefix for better results in retrieval-based tasks.} across tasks. We report BGE-small-en-v1.5 results under both mean pooling (BGE-small-mean), as it serves as APE's training teacher, and CLS pooling (BGE-small-cls), as recommended by the authors.
\begin{table}[t!]
    \centering
    \small
    \begin{tabularx}{\columnwidth}{llrr}
    \toprule
     \textbf{Type} & \textbf{Model} & \textbf{Size} & \textbf{Citation} \\
     \midrule
     \multirow{2}{*}{Prop} & SSE-T5  & 879M & \multirow{2}{*}{\citet{chen-etal-2024-sub}} \\
                           & SSE-GTR & 879M & \\
     \midrule
     \multirow{3}{*}{Sent} & BGE-small & 33M  & \multirow{3}{*}{\citet{bge_embedding}} \\
                           & BGE-base  & 109M & \\
                           & BGE-large & 335M & \\ \cmidrule{4-4}
                           & GTE-large & 335M & \citet{li2023towards} \\
     \midrule
     \multirow{2}{*}{Inst} & Embed-Gemma & 308M & \citet{vera2025embeddinggemma} \\
                           & Qwen3-Embed & 596M & \citet{zhang2025qwen3} \\
    \bottomrule
    \end{tabularx}
    \caption{Variable-size (Prop), fixed-size (Sent) and instruction-tuned fixed-size (Inst) baselines implemented along with their parameter counts.}
    \label{tab:baselines}
\end{table}

To isolate the architectural contribution from the training data, we fine-tune BGE-small-en-v1.5 on the APE training data by minimizing the cosine distance between the sentence embedding and the mean of its ground-truth proposition embeddings (BGE-small-prop). A strong BGE-small-prop would suggest the gains are data-driven rather than architectural. To further support the architectural claim, we also train APE solely on SSE data (proposition-decomposed, like APE training data) and report the results in Appendix~\ref{apx:ape-vs-sse}.

Moreover, since APE relies on a discrete pipeline for training data generation (namely, LLM-based proposition extraction followed by independent encoding of each proposition using a pretrained sentence transformer) we also measure this pipeline's own performance on the benchmarks. Improved APE performance relative to the discrete pipeline would provide strong evidence that, despite being orders of magnitude smaller, APE can correct biases present in its training signal. This pipeline is marked as APE-discrete.

\paragraph{Downstream benchmarks} We evaluate APE zero-shot on two benchmarks targeting different aspects of propositional understanding.

\textsc{PAWS-Wiki} \citep{zhang-etal-2019-paws} tests paraphrase detection on adversarially constructed pairs with high lexical overlap but distinct propositional content. This is a notoriously difficult setting for fixed-size encoders, whose collapsed representations often fail to distinguish beyond surface form. Therefore, it is particularly suited to measure whether a model's embeddings capture subtle differences at the proposition level. Being Wikipedia-derived, this benchmark is in-distribution for APE.

\textsc{SNLI} \citep{bowman-etal-2015-large} tests entailment detection as binary classification, which directly probes the asymmetric H2P scoring rule: a hypothesis is entailed by a premise if and only if all its propositions are covered, which H2P is designed to capture. \textsc{SNLI} is out-of-distribution for APE.

Fixed-size encoders are evaluated by ranking pairs by cosine similarity, from which AUC and Average Precision (AP) are computed against binary ground-truth labels. APE and SSE are evaluated using the proposition-level scoring rules from Section~\ref{subsec:inf-and-score}; we report all three rules for APE and the best-performing rule per benchmark for SSE. Additionally, we report multi-atom results, i.e., scores restricted to pairs where APE identified multiple propositions in at least one sentence.

Diagnostic results on standard semantic textual similarity (STS) benchmarks from MTEB \citep{muennighoff2023mteb} are reported in Appendix~\ref{apx:additional-benchmarks} as evidence of no catastrophic forgetting compared to the teacher encoder.

\paragraph{PropSearch} We evaluate APE's and SSE's decomposition quality on \textsc{PropSearch} (Section~\ref{subsec:propsearch}), reporting Recall@1 and MRR stratified by source sentence proposition count ($\texttt{n\_atoms}\in\{2,3,4,5,6+\}$). The $\texttt{n\_atoms}\geq6$ stratum tests out-of-distribution generalization beyond APE's training bound of 5 propositions. The benchmark is also out-of-distribution in register, covering scientific abstracts versus APE's Wikipedia-derived training data. We use H2P scoring for retrieval, and include fixed-size models as a control group under standard retrieval. While not specifically instruction-tuned, BGE models do prepend a \textit{"query:"} prefix in retrieval tasks. Therefore, we apply that prefix in their \textsc{PropSearch} evaluation.

\paragraph{Cardinality} We evaluate whether APE and SSE recover the correct proposition count per sentence, as defined by \textsc{PropSearch} ground-truth. APE infers cardinality implicitly from active slots, while SSE relies on an external segmenter, making this a direct comparison of learned versus pipeline-based decomposition. Since atomic decomposition is not uniquely defined, exact cardinality should be interpreted cautiously, as many disagreements reflect near-equivalent decompositions differing only in granularity; we therefore report both exact and $\pm1$ accuracy. Additionally, we report cardinality results on the held-out set (split into calibration and evaluation only for this task).\\

\noindent All APE results are obtained with an activity threshold of $0.6$, the optimal value on the held-out set.

\section{Results}
\label{sec:results}

We present results on the downstream benchmarks and \textsc{PropSearch}, followed by an analysis of slot activity prediction and slot interpretability. A qualitative analysis of APE's behavior in presence of diverse linguistic phenomena and common failure cases can be found in Appendix~\ref{apx:qualitative-analysis}.

\paragraph{PAWS-Wiki} Results are shown in Table~\ref{tab:paws-main}. APE (HA) outperforms all baselines by a large margin: $+20.3$ AUC and $+20.8$ AP over its teacher backbone (BGE-small-mean), $+7.1$ AUC over the best fixed-size baseline (Qwen3-Embed), and $+5$ AUC over SSE models.
\begin{table}[t!]
    \centering
    \small
    \begin{tabularx}{\columnwidth}{lCC}
    \toprule
    \textbf{Model} & \textbf{AUC} & \textbf{AP} \\
    \midrule
    APE (HA) & \textbf{81.1 (82.1)} & \textbf{77.1 (78.6)} \\
    APE (MaxSim) & 80.1 (81.0) & 76.4 (78.0) \\
    APE (H2P) & 77.3 (78.4) & 73.1 (75.2)\\\vspace{-5pt}\\
    APE-discrete (HA) & \underline{77.8} (\underline{78.0}) & \underline{74.5} (\underline{74.7}) \\\vspace{-5pt}\\
    SSE-T5 (HA) & 76.0 (76.4) & 73.4 (73.9) \\
    SSE-GTR (HA) & 75.8 (76.2) & 72.9 (73.5) \\ \midrule
    BGE-small-mean & 60.8 (60.6) &  56.3 (56.1) \\
    BGE-small-cls & 60.5 (60.4) & 56.0 (55.8) \\
    BGE-small-prop & 64.4 (64.4) & 59.1 (59.1) \\
    BGE-base-cls & 61.8 (61.7) & 57.7 (57.6) \\
    BGE-large-cls & 64.2 (63.9) & 60.6 (60.4) \\
    GTE-large & 64.5 (64.3) & 59.2 (58.9) \\  \midrule 
    Embed-Gemma & 66.1 (66.0) & 62.9 (62.9) \\ 
    Qwen3-Embed & 74.0 (73.9) & 67.0 (66.7) \\ 
    \bottomrule
    \end{tabularx}
    \caption{Results on the \textsc{PAWS-Wiki} benchmark. Numbers in parentheses refer to the multi-atom subset.}
    \label{tab:paws-main}
\end{table}
The large gains suggest that APE is correctly extracting and representing propositions, and detecting differences between the propositional content of sentence pairs. Most fixed-size encoders assign uniformly high similarity scores, often reducing the task to near-random ranking \cite{zhang-etal-2019-paws}. The strong performance of APE-discrete and SSE confirms that proposition decomposition directly addresses this failure mode. On the multi-atom subset (sentences deemed propositionally complex), APE improves while all fixed-size baselines degrade, widening the gap further.

BGE-small-prop, the fixed-size encoder fine-tuned on APE's training data, improves by only $3.6$ AUC over its pretrained counterpart (BGE-small-mean), confirming that the gains are primarily architectural rather than a consequence of training distribution (see also Appendix~\ref{apx:ape-vs-sse}). The improved performance of APE compared to its discrete counterpart (despite relying on only 0.03\% of the parameters) suggests that the model can generalize and learn beyond the biases of its teacher pipeline.

Among APE's scoring rules, HA and MaxSim perform comparably and both outperform H2P, consistent with \textsc{PAWS-Wiki} being a symmetric task where H2P's asymmetric penalty is inappropriate. The two rules produce identical scores when APE predicts equal slot counts for both sentences, which is common given the benchmark's uniform syntactic structure.

\paragraph{SNLI} Results are shown in Table~\ref{tab:snli-main}. Fixed-size sentence encoders perform substantially better on \textsc{SNLI} than on \textsc{PAWS-Wiki}, as entailment detection is a more natural test of sentence-level similarity and does not rely on adversarial surface-form manipulation.
\begin{table}[t!]
    \centering
    \small
    \begin{tabularx}{\columnwidth}{lCC}
    \toprule
    \textbf{Model} & \textbf{AUC} & \textbf{AP} \\
    \midrule
    APE (HA) & 82.9 (83.6) & 68.9 (68.7) \\
    APE (MaxSim) & 81.1 (81.2) & 65.1 (63.3) \\
    APE (H2P) & \underline{84.1} (\textbf{85.2}) & \underline{72.3} (\underline{73.6})\vspace{5pt} \\
    APE-discrete (H2P) & 83.3 (83.2) & \textbf{74.4 (74.2)} \\\vspace{-5pt}\\
    SSE-T5 (H2P) & 80.7 (81.1) & 69.1 (69.2) \\
    SSE-GTR (H2P) & 76.9 (76.9) & 65.4 (64.8) \\ \midrule
    BGE-small-mean & 81.0 (81.1) &  65.2 (63.8) \\
    BGE-small-cls & 81.1 (81.4) & 65.3 (64.1) \\
    BGE-small-prop & 81.4 (81.4) & 65.8 (64.3) \\
    BGE-base-cls & 81.4 (81.8) & 65.6 (64.4) \\
    BGE-large-cls & 82.0 (82.3) & 66.6 (65.4) \\
    GTE-large & 80.6 (80.7) & 64.8 (63.5) \\ \midrule
    Embed-Gemma & \textbf{84.2} (84.3) & 68.5 (67.0) \\ 
    Qwen3-Embed & 81.2 (81.3) & 65.3 (64.0) \\ 
    \bottomrule
    \end{tabularx}
    \caption{Results on the \textsc{SNLI} benchmark. Numbers in parentheses refer to the multi-atom subset.}
    \label{tab:snli-main}
\end{table}
Despite this, APE (H2P) still achieves $+3.1$ AUC and $+7.1$ AP over its teacher backbone. Compared to the best instruction-tuned fixed-size baseline (EmbeddingGemma), APE is almost on par ($-0.1$ AUC) with its overall performance while scoring $+3.8$ AP, and outperforms it on the multi-atom subset, scoring $+6.6$ AP. Compared to the best SSE model, APE scores $+3.4$ AUC and $+3.2$ AP overall. H2P outperforms HA by a significant margin, which confirms its fit for entailment detection.

While APE leads on AUC over its discrete counterpart, it achieves slightly lower AP. Compared to \textsc{PAWS-Wiki}, \textsc{SNLI} texts tend to be shorter and overall simpler, meaning that the discrete pipeline has a lower chance of incorrectly splitting the text and induce a chain of errors. Indeed, as complexity increases (i.e. on the multi-atom subset), APE performance improves across both AUC and AP, while APE-discrete shows the opposite behavior.

\paragraph{PropSearch} Table~\ref{tab:propsearch-mrr} reports MRR on \textsc{PropSearch} stratified by propositional complexity. APE achieves the highest MRR overall, with EmbeddingGemma a close second. At the lowest complexity level (2 propositions), EmbeddingGemma slightly outperforms APE by $0.9$ MRR points. However, as complexity increases ($\ge3$ propositions), APE maintains a consistent lead. Notably, APE outperforms its teacher encoder by up to $12.7$ MRR points.
\begin{table}[t!]
    \centering
    \small
    \begin{tabularx}{\columnwidth}{lXXXXXX}
    \toprule
    \textbf{Model} & \textbf{Tot} & ~~~\textbf{2} & ~~~\textbf{3} & ~~~\textbf{4} & ~~~\textbf{5} & ~~\textbf{6+}\\
    \midrule
    APE (H2P) & \textbf{96.0} & \underline{98.5} & \underline{\textbf{97.7}} & \textbf{96.9} & \textbf{95.3} & \textbf{91.4}\\\vspace{-5pt}\\ 
    SSE-T5 (H2P) & 67.7 & 80.4 & 72.6 & 68.4 & 61.9 & 55.4 \\
    SSE-GTR (H2P) & 73.3 & 85.0 & 78.8 & 74.9 & 67.8 & 62.2 \\ 
    \midrule
    BGE-small-mean & 88.4 &  96.9 & 92.2 & 89.1 & 84.8 & 78.7\\
    BGE-small-cls & 90.5 & 97.2 & 93.4 & 91.1 & 87.5 & 83.4 \\
    BGE-small-prop & 91.4 & 98.3 & 94.7 & 92.1 & 88.7 & 83.5 \\
    BGE-base-cls & 92.6 & 98.3 & 95.3 & 93.3 & 90.3 & 85.9 \\
    BGE-large-cls &  92.6 & 98.2 & 95.1 & 93.0 & 90.2 & 86.2\\
    GTE-large & 89.7 & 97.2 & 93.4 & 90.6 & 86.2 & 81.0 \\ \midrule
    Embed-Gemma & \underline{95.8} & \textbf{99.4} & \underline{\textbf{97.7}} & \underline{96.4} & \underline{94.7} & \underline{90.9} \\ 
    Qwen3-Embed & 92.0 & 97.9 & 94.7 & 92.6 & 89.7 & 85.1 \\ 
    \bottomrule
    \end{tabularx}
    \caption{Results on the \textsc{PropSearch} benchmark (MRR overall and for different complexity levels). The \textit{Tot} metric represents the macro average across classes.}
    \label{tab:propsearch-mrr}
\end{table}

 SSE models show particularly steep degradation with complexity, which might be attributed to their decoupled discovery-representation pipeline. Indeed, span boundaries become less reliable as sentences grow more complex, and errors propagate into the representation with no mechanism for recovery. This is confirmed by inspecting the 1-atom stratum, which is trivial for fixed-size encoders, since decomposition is the only possible source of error. Here, SSE-GTR only achieves $95.9\% $ Precision@1, well below APE's $99.8\%$.

\begin{figure}[t!]
    \centering
    \includegraphics[width=1.0\linewidth]{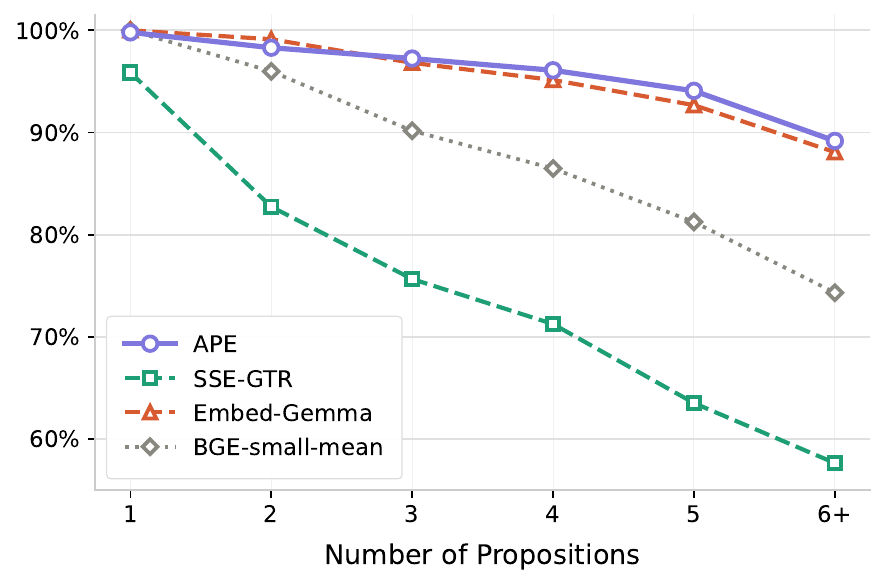}
    \caption{Performance on PropSearch by sentence complexity measured by Precision@1.}
    \label{fig:prop-search}
\end{figure}

Figure~\ref{fig:prop-search} shows the full Precision@1 trends for four representative models: APE, SSE-GTR (best-performing SSE model), EmbeddingGemma (best-performing fixed-size encoder), and BGE-small-mean (APE's teacher encoder).
Most notable is the $\texttt{n\_atoms} \geq6$ stratum ($5{,}369$ query propositions), which lies outside APE's training distribution: APE achieves the highest Precision@1 at $89.2\%$, ahead of EmbeddingGemma ($88.1\%$). Despite never training on sentences with more than 5 propositions (and never producing more than 5 active atomic embeddings), APE's slot mechanism generalizes gracefully beyond its training.

\subsection{Efficiency}
APE achieves $120\times$ higher throughput and $19\times$ lower memory footprint than the SSE pipeline (segmenter + encoder), while producing comparable proposition counts ($1.73$ vs $1.94$ per sentence on $1{,}000$ \textsc{SNLI} sentences). Over $93\%$ of SSE's latency comes from the external segmentation stage alone. This confirms that decoupling proposition discovery from representation is the primary computational bottleneck.

\subsection{Slot Activity and Cardinality Prediction}
We now focus on APE's ability to scale its representation with input complexity. Table~\ref{tab:cardinality} reports the performance on proposition cardinality prediction.
\begin{table}[t!]
\small
\begin{tabularx}{\columnwidth}{lcccc}
\toprule
 & \multicolumn{2}{c}{\textbf{Held-out Set (Eval)}} & \multicolumn{2}{c}{\textbf{\textsc{PropSearch}}} \\ \midrule
K & APE & \textsc{SSE} & APE & \textsc{SSE} \\ \midrule
1 & 88.6 (\underline{97.3}) & 34.8 (92.6) & 36.4 (\underline{76.5}) & 10.5 (62.5) \\
2 & 74.3 (94.3) & 68.6 (\underline{95.0}) & 53.9 (\underline{89.8}) & 46.0 (86.5) \\
3 & 62.5 (92.4) & 65.1 (\underline{96.7}) & 55.3 (92.3) & 54.0 (\underline{94.5}) \\
4 & 55.2 (\underline{97.5}) & 51.1 (91.4) & 44.9 (\underline{91.7}) & 36.0 (83.2) \\
5 & 67.9 (\underline{94.1}) & 26.8 (73.8) & 50.4 (\underline{82.4}) & 19.2 (55.9) \\
\bottomrule
\end{tabularx}
\caption{Cardinality prediction on the held-out set and \textsc{PropSearch}. Numbers in parentheses indicate $\pm1\%$.}
\label{tab:cardinality}
\end{table}
APE generally outperforms the SSE segmenter by a significant margin, with only a few exceptions. Most importantly, while the SSE segmenter seems to be biased toward predicting 2-3 propositions per sentence, APE remains more balanced. We empirically find that, when APE overpredicts cardinality, the additional active slots fall close to other active embeddings in the representation space. Merging slots over a threshold is something we will investigate in future work.

\subsection{Slot Interpretability}
\label{subsec:prop-seed}
Since APE's proposition discovery and representation are fully latent, we interpret slots via \textit{proposition seeding}. Given a seed proposition $p$ and a sentence $x$, APE encodes both: the seed produces a single active embedding $\mathbf{e}^p$, and the sentence produces a bag $\hat{\mathbf{E}}=\{\mathbf{e}_1,\dots,\mathbf{e}_{\hat{N}}\}$. The slot most aligned with the seed is $\arg\max_i\, s(\mathbf{e}_i, \mathbf{e}^p)$.
\begin{figure}[t!]
    \centering
    \includegraphics[width=0.9\linewidth]{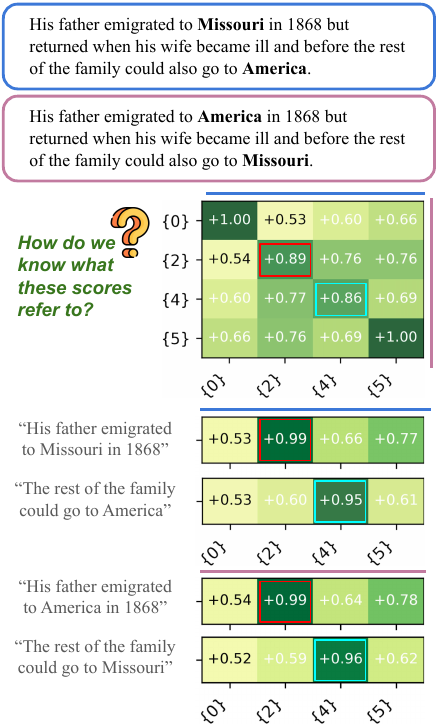}
    \caption{Slot interpretation via proposition seeding.}
    \label{fig:seed-propositions}
\end{figure}
Figure~\ref{fig:seed-propositions} illustrates this on an adversarial \textsc{PAWS-Wiki} pair. Both sentences are encoded into four active slots each, yielding a $4\times4$ similarity matrix. Without seeding, slot content is opaque; with atomic proposition seeds, assignments can be interpreted. Slots $\{0\}$ and $\{5\}$ show perfect self-similarity across the swapped pair, while slots $\{2\}$ and $\{4\}$ differ. Seeding reveals that the latter correspond exactly to the propositions with swapped locations (\textit{Missouri} vs \textit{America}). The BGE-small backbone assigns $0.996$ cosine similarity to the same pair, collapsing this propositional distinction into a single score.

\section{Conclusion}

We introduced Atomic Proposition Embeddings (APE), a novel embedding paradigm that represents sentences as variable-size bags of proposition embeddings by applying a slot attention mechanism over a pretrained transformer backbone inspired by object detection in computer vision. Unlike fixed-size sentence embeddings, APE produces a number of vectors that scales with the propositional complexity of the input, with each vector corresponding to an atomic proposition discovered and encoded end-to-end. Such propositions are represented as self-contained units of meaning, independent from other propositions in the sentence. APE matches or outperforms much larger sentence encoders on \textsc{PAWS-Wiki} and \textsc{SNLI} with no task-specific fine-tuning. Notably, APE beats the very discrete pipeline (LLM-based proposition extraction and encoding via a pretrained sentence transformer) it learns from on several metrics, which suggests it is able to generalize beyond its training. APE also leads on \textsc{PropSearch}, a new retrieval benchmark we introduce for evaluating proposition decomposition and representation models. Compared to existing proposition-level embedding methods, APE achieves consistently higher performance at a fraction of the parameter count and inference time.

On sentences with more than 5 propositions, i.e., beyond APE's training bound, the slot mechanism degrades gracefully, forming a coarser representation that still outperforms other proposition-level embedding models and fixed-size baselines on retrieval. This suggests that slots capture structural properties of propositions that generalize beyond the training cardinality.

Finally, the proposition seeding technique introduced in Section~\ref{subsec:prop-seed} provides an interface for inspecting what individual slots encode and opens a path toward interpretable sentence representations.

\section*{Limitations}

APE represents sentences as bags of proposition embeddings, deliberately discarding the relational structure that connects propositions within a sentence. That is, causal, temporal and discourse relations in general are not encoded. This makes APE a partial rather than a general-purpose sentence representation model, and tasks that require reasoning over inter-propositional relations are outside of its current scope. Even if there is no evidence of severe catastrophic forgetting, APE still slightly under-performs its teacher in such tasks. 

Training APE requires proposition-decomposed supervision, which must be synthetically generated to obtain in sufficient quantity. While this pipeline is reproducible and relatively inexpensive, it introduces a dependency on the quality and consistency of LLM-generated annotations, and the resulting training data may not extensively cover all linguistic phenomena. Furthermore, APE is trained via knowledge distillation from a frozen sentence encoder, meaning the quality of its proposition embeddings is bounded by the representational capacity of the teacher. While we show that APE can achieve higher performance compared to the discrete pipeline it learns from, which mitigates the limitation, we have not investigated this further at this time.

Finally, APE is trained and evaluated exclusively on individual sentences. Whether the slot mechanism extends as-is to longer texts such as paragraphs or documents, where proposition counts are considerably larger, remains an open question that we will investigate in the future.

\section*{Acknowledgments}
We acknowledge ISCRA for awarding this project access to the LEONARDO supercomputer, owned by the EuroHPC Joint Undertaking, hosted by CINECA (Italy).


\bibliography{custom}

\appendix

\section{Appendix}
\label{sec:appendix}

\subsection{Training Data}
\label{apx:train-data}
In this section, we go into further details of the training data generation process, namely data sourcing, proposition extraction and validation.

\paragraph{Generation prompt} The prompt we give gpt-oss-120b \citep{openai2025gptoss120bgptoss20bmodel} to generate the training set is:\vspace{5pt}
\fbox{
    \parbox{0.95\linewidth}{
        \texttt{Extract atomic propositions from a given sentence. Such propositions need to be self-contained and independent. That is, they must not contain implicit or explicit references to other propositions.\\ \\
        Return the output as a Python list. Sentence: \{sentence\}
        }
    }
}\vspace{5pt}

\paragraph{Singletons} Since the vast majority of WikiSplit sentences \cite{botha-etal-2018-learning} are split into at least two propositions (WikiSplit, by design, mostly contains sentences with complex propositional structure), we augment the dataset by generating \texttt{(atom, paraphrased\_atom)} pairs using the same LLM.\footnote{Technically, we could have simply used \texttt{(atom, atom)} identity pairs, but we chose to include paraphrases to create more challenging training examples.} We generate over $100{,}000$ of such pairs. However, training ablations show that $20{,}000$ singletons was enough training signal for the model to detect single-proposition sentences.

\begin{figure}[t!]
    \centering
    \includegraphics[width=1.0\linewidth]{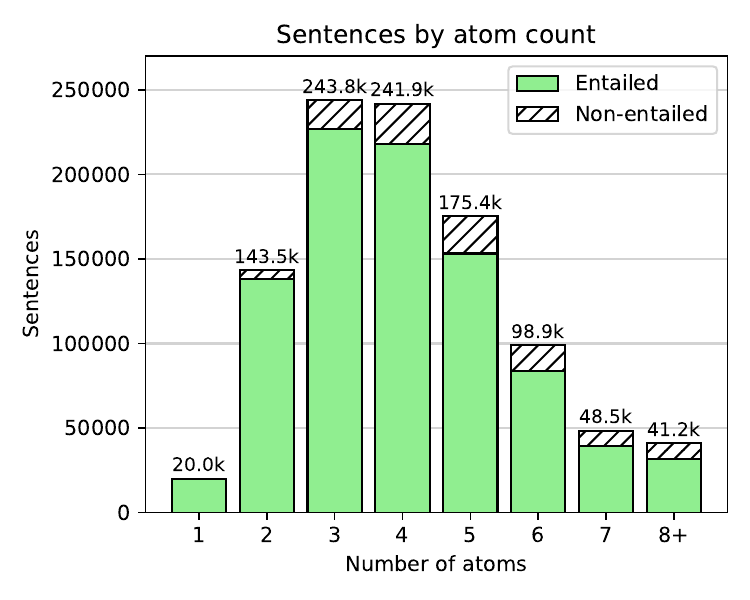}
    \caption{Sentences by atom count in APE training data. The patterned portions of the bars indicate training pairs in which nli-deberta-v3-large predicts that at least one atom is not entailed by the source sentence.}
    \label{fig:training-dist}
\end{figure}

\paragraph{Validation} As an automatic data validation step, we run an NLI model, nli-deberta-v3-large \citep{reimers-gurevych-2019-sentence, he2021debertav3}, to estimate entailment between each atom and its source sentence. Out of $993{,}285$ non-singleton examples and $4{,}164{,}437$ \texttt{(atom, sentence)} pairs, we estimate $134{,}280$ non-entailed pairs ($3.2\%$ of total pairs) spread across $102{,}701$ sentences ($10.34\%$ of total sentences). We filter out sentences that contain at least one non-entailed proposition from the training set, which leaves us with $890{,}584$ clean, non-singleton examples. Figure~\ref{fig:training-dist} shows the full training data distribution.

Additionally, we manually validate a random sample of 200 training instances as a general assessment of the training set quality. We define two validation criteria:
\begin{itemize}
    \item \textbf{Atomicity}, to check whether all extracted propositions can be considered atomic.
    \item \textbf{Coverage}, to check whether the whole propositional content of the source sentence is covered by the extracted propositions.
\end{itemize}
We find that, in the extracted sample, $93\%$ of the examples satisfy the atomicity criterion, and $94\%$ of the examples satisfy the coverage criterion.

\subsection{\textsc{PropSearch}}
\label{apx:propsearch}
\begin{figure}[h]
    \centering
    \includegraphics[width=1.0\linewidth]{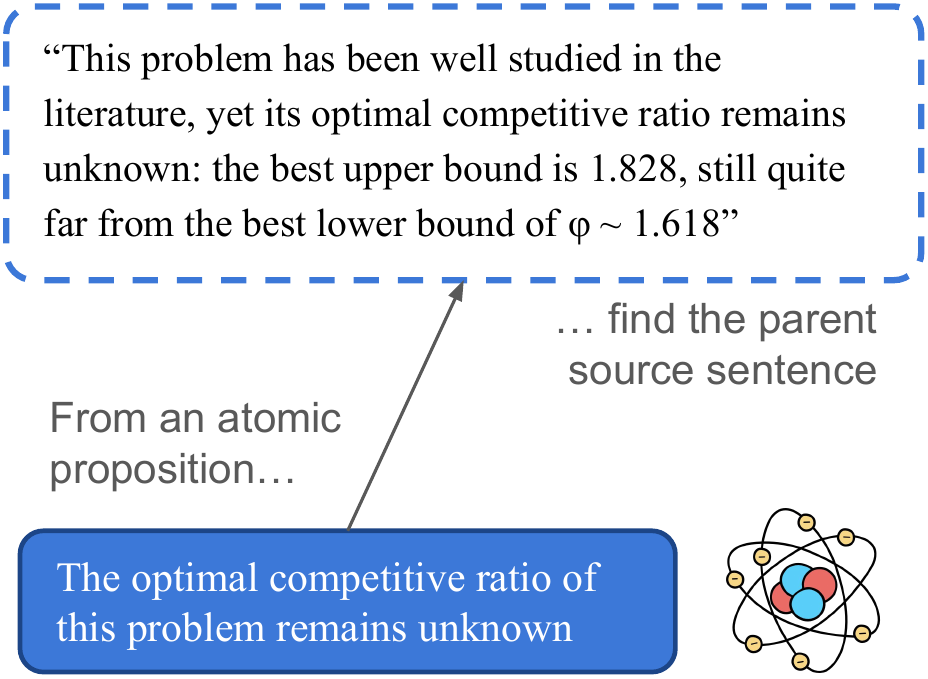}
    \caption{Illustrative example from \textsc{PropSearch}.}
    \label{fig:propsearch-example}
\end{figure}

Here, we detail the process of the \textsc{PropSearch} benchmark creation, including data sourcing, pre-processing, generation and validation. Figure~\ref{fig:propsearch-example} shows the retrieval task from \textsc{PropSearch}. Given an atomic proposition, a model must retrieve the original sentence from which that proposition has been extracted.

Below, we describe the data collection and generation process, followed by the automatic and manual validation procedure.

\paragraph{Dataset creation} First, we source texts from scientific abstracts \citep{clement2019arxiv}. In particular, we randomly sample $59{,}985$ abstracts ($3\%$ of the original 2M dataset). Then, we use segment-any-text (SaT) models \citep{frohmann-etal-2024-segment}, specifically sat-3l-sm, to segment every abstract into a list of sentences. At this point, we exclude sentences shorter than 15 characters or longer than 200 characters and randomly sample $15{,}000$ sentences. Finally, we use Claude Sonnet 4.6 \citep{anthropic_claude_sonnet_46_2026} to extract propositions from the given sentences. The system prompt we use is:\vspace{5pt}
\fbox{
    \parbox{0.95\linewidth}{
        \texttt{Extract atomic propositions from the given sentence. The propositions need to be independent (for instance, no pronouns that refer to entities outside the proposition itself) and connectives between propositions need to be discarded.\\ \\
        If the sentence only has one atomic proposition, return a singleton.\\ \\
        Return the output as a Python list.
        }
    }
}\vspace{5pt}

This leaves us with $14{,}867$ sentences and $42{,}971$ atoms, which is the starting point of\textsc{PropSearch} prior to validation.

To make the task more challenging, we augment the corpus with $300{,}000$ confounding sentences from the \textit{papers with abstracts} dataset,\footnote{\url{https://huggingface.co/datasets/pwc-archive/papers-with-abstracts}, derived from the Papers with Code dataset (\url{https://paperswithcode.com})} extracted using the same SaT model.

\paragraph{Benchmark validation} Beyond the quality of LLM-based decomposition, we have no guarantee that one query proposition can be found in \textit{exactly} one sentence in the augmented corpus. Therefore, we first extract, for each query proposition, the top 50 similar sentences using EmbeddingGemma \citep{vera2025embeddinggemma}. Then, we run an NLI cross-encoder, nli-deberta-v3-large, on each possible \texttt{(query\_proposition, candidate\_sentence)} pair for two distinct purposes:

\begin{itemize}
    \item Validation of LLM-based decomposition. We remove every proposition that is not entailed by the parent sentence. However, we retain the parent sentence along with the entailed propositions keeping track of the original atom count. In total, $6.19\%$ of propositions are deemed not entailed, and $12.42\%$ of sentences contained at least one non-entailed proposition; 73 sentences are completely removed, as all the corresponding propositions were classified as not entailed.
    \item Extraction of query propositions entailed by multiple sentences in the corpus. In total, $19{,}178$ propositions are uniquely entailed by one sentence, while $21{,}133$ propositions are entailed by at least two sentences.
\end{itemize}

Concerning the latter point, \textit{entailment} does not imply \textit{containment}, which is what \textsc{PropSearch} should test. Therefore, with the aim of disambiguating between entailment and the stricter notion of containment, we use gpt-oss-120b with the following prompt:\vspace{5pt}
\fbox{
    \parbox{0.95\linewidth}{
        \texttt{Given a proposition and a sentence, you need to distinguish between the proposition being:\\
- **Entailed** by the sentence (looser condition)\\
- **Contained** explicitly in the sentence (stricter condition). It does not need to be the *exact* phrasing.\\\\
Only reply with a json array: {"type": "entailed"} or {"type": "contained"}.
        }}
    }
\vspace{5pt}

A manual validation of a sample of 200 instances from this LLM-based classification shows that, while gpt-oss-120b shows low precision ($0.53$), that is, many $entailed$ wrongly classified as $contained$, it achieves very high recall ($0.96$), that is, very few $contained$ classified as $entailed$. This is actually desirable, as the second mistake is much more severe in this context than the first.

Through this process, we recover $17{,}159$ propositions, which are classified as entailed but not contained. Propositions classified as contained by more sentences are removed. This leaves us with a total of $36{,}337$ query propositions, $13{,}020$ source sentences, and $300{,}000$ confounding sentences.

Finally, we run a manual quality check on a sample of 200 \texttt{(query, source\_sentence)} instances, and find that over $96\%$ of instances are high quality. We also find that Claude Sonnet 4.6 tends to extract a lower number of atomic propositions compared to gpt-oss-120b.

\begin{figure}[t!]
    \centering
    \includegraphics[width=1.0\linewidth]{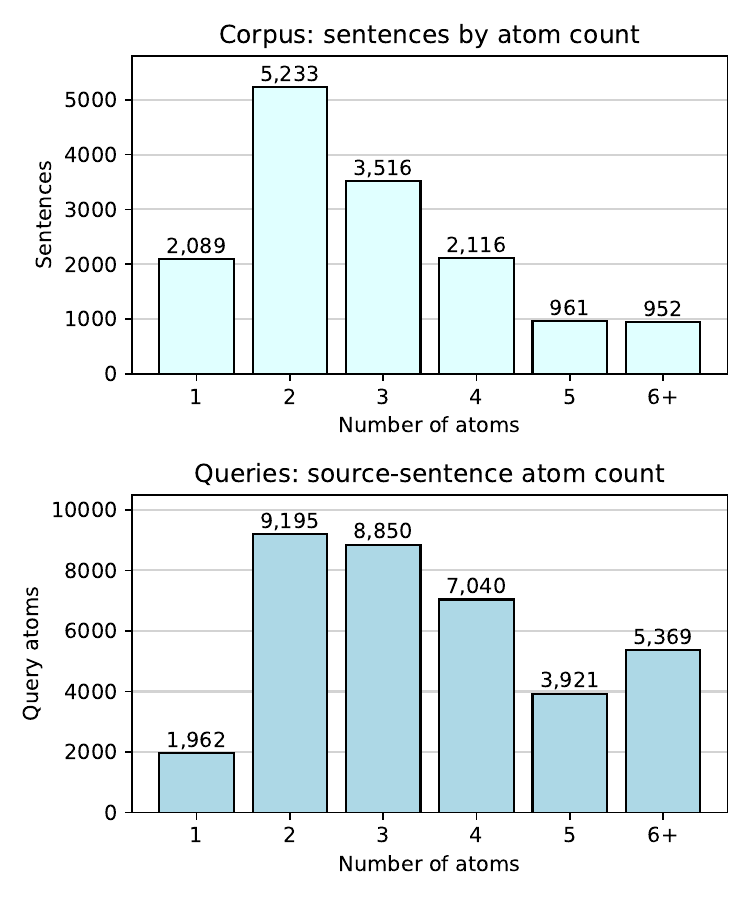}
    \caption{Atom-count distributions for the \textsc{PropSearch} benchmark. On top, number of source sentences (excluding confounders) in the retrieval corpus ($14{,}867$ total, the $13{,}020$ containing uniquely contained atoms plus the remaining ones containing either non-entailed atoms or not uniquely-contained atoms) by atom count. On the bottom, Distribution of source-sentence atom count over $36{,}337$ query propositions. The 6+ bucket aggregates all sentences with six or more atoms.}
    \label{fig:propsearch-dist}
\end{figure}

\paragraph{Distribution} Figure~\ref{fig:propsearch-dist} shows the distributions of atomic proposition counts in the \textsc{PropSearch} dataset. While most of the source sentences distribute around the 2-3 propositions mark, the source-sentence atom count by query atom is more balanced, as the fewer sentences with higher atom counts are associated to more query propositions.

\subsection{Experiments with Alternative Backbones}
\label{apx:alternative-backbones}

Table~\ref{tab:backbone-ablations} shows the results of training APE using different encoder backbones. We test BGE-small-en-v1.5 and BGE-base-en-v1.5 \cite{bge_embedding}, referred to as BGE-small and BGE-base in the table for brevity, all-mpnet-base-v2 (mpnet base model introduced in \citet{3495724.3497138}, fine-tuned sentence transformer version available on Hugging Face\footnote{\url{https://huggingface.co/sentence-transformers/all-mpnet-base-v2}}), referred to as all-mpnet in the table, and all-MiniLM-L6-v2 \cite{reimers-gurevych-2019-sentence}, referred to as MiniLM in the table.

Most of the gains are on \textsc{PAWS-Wiki} \cite{zhang-etal-2019-paws}, where models go from scoring quasi-random to outperforming most fixed-size zero-shot baselines, with gains up to $20$ AUC points.
\begin{table}[h]
    \centering
    \small
    \begin{tabular}{lrrr}
    \toprule
    \textbf{Encoder} & \textbf{PAWS} & \textbf{SNLI} & \textbf{PropSearch} \\
    \midrule
    BGE-small & 81.1 (\color{blue}+20.3\color{black}) & 84.1 (\color{blue}+3.1\color{black}) & 96.0 (\color{blue}+7.6\color{black}) \\
    \midrule
    all-mpnet & 82.3 (\color{blue}+17.1\color{black}) & 84.7 (\color{blue}+1.4\color{black}) & 94.6 (\color{blue}+13.2\color{black}) \\
    BGE-base & 81.8 (\color{blue}+19.8\color{black}) & 83.7 (\color{blue}+1.6\color{black}) & 96.5 (\color{blue}+4.7\color{black}) \\
    MiniLM & 79.7 (\color{blue}+16.6\color{black}) & 81.8 (\color{blue}+1.1\color{black}) & 94.9 (\color{blue}+9.6\color{black}) \\
    \bottomrule
    \end{tabular}
    \caption{APE performance (AUC, MRR) across different encoder backbones. The \color{blue}blue \color{black} number in parentheses indicates the performance gap between APE and its backbone encoder. Training uses mean-pooled representations from the teacher encoder for all presented models.}
    \label{tab:backbone-ablations}
\end{table}
A significant performance gain can also be observed on \textsc{PropSearch}, where models all reach the $94.5$ MRR (macro average) mark after APE training, starting from very different baseline performances. With the exception of BGE-small, gains are less noticeable on \textsc{SNLI} \cite{bowman-etal-2015-large}, where baseline models already achieve high scores.

\subsection{Scaling APE}
\label{apx:scale-ape}
We experimented with scaling the number of atoms (1) under the same configuration, and (2) using a larger backbone with a larger decoder (6 layers, 12 heads). We test two $\texttt{max\_atoms}$ values: $5$ ($83\%$ of the training dataset) and $8$ ($98.5\%$ of the training dataset).
\begin{figure}[h]
    \centering
    \includegraphics[width=1.0\linewidth]{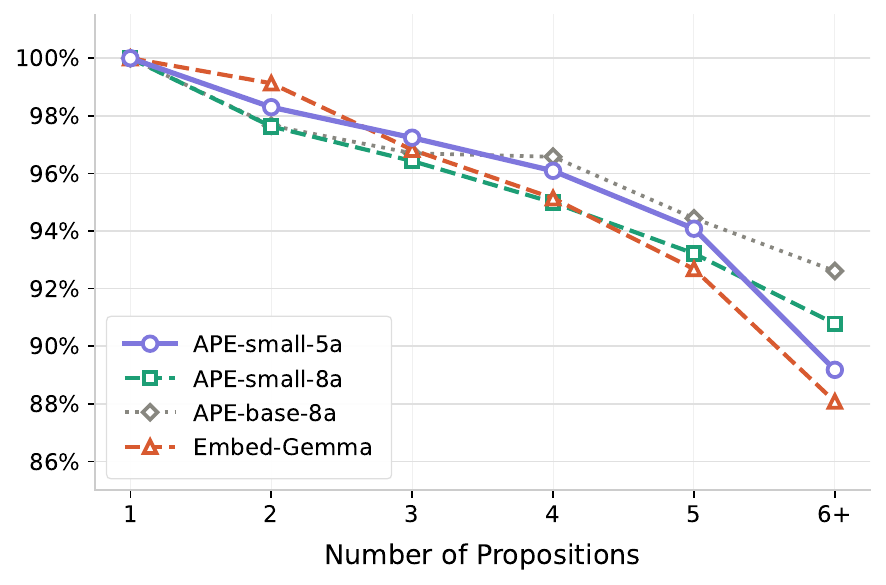}
    \caption{Performance of APE models trained with $\texttt{max\_atoms}=5$ and $\texttt{max\_atoms}=8$.}
    \label{fig:ape-scaling}
\end{figure}
Figure~\ref{fig:ape-scaling} shows how training APE on a higher number of atoms significantly improves its retrieval performance at high complexity levels, while making it slightly less precise at lower complexity levels.

\subsection{Training Hyperparameters}
\label{apx:hyperparameters}
The encoder backbone is frozen for the first $3{,}000$ steps, during which only the decoder, embedding head, and activity head are trained with a learning rate of $10^{-4}$. The backbone is subsequently unfrozen and trained with a lower learning rate of $2\times10^{-5}$. Both parameter groups use AdamW with weight decay $10^{-2}$. A cosine schedule with $500$ warmup steps is applied throughout. Training runs for 3 epochs with a batch size of 64 and mixed precision (FP16). We experiment with different values of $\lambda_{\text{rep}}$ specifically, finding that higher values led to improved cardinality prediction but worse embedding quality. The value in the tested ones $\{0.05, 0.1, 0.2, 0.3, 0.4, 0.5\}$ that achieved the best trade-off was $0.1$.

With these hyperparameters, training APE with a BGE-small-en-v1.5 backbone takes approximately 1.5 hours on a single A100 GPU.

We do not carry out multiple trainings with different seeds. The reported results are therefore from a single run, for each trained model.

\subsection{Gemma and Qwen Instructions}
\label{apx:embedding-instructions}
\paragraph{EmbeddingGemma} For \textsc{PAWS-Wiki}, we use the \texttt{``task: sentence similarity | query:''} instruction for EmbeddingGemma on both sentences, as recommended in the model card. Initially, we tried both \texttt{``task: fact checking | query:''} and \texttt{``task: entailment detection | query:''} instructions for \textsc{SNLI}, falling back to \texttt{``task: sentence similarity | query:''} as it outperformed other instructions by a large margin. For \textsc{PropSearch}, we use the standard \texttt{``task: search result | query:''} for propositions and \texttt{``title: {"none"} | text: ''} for sentences.

\paragraph{Qwen3-Embedding} For \textsc{PAWS-Wiki}, we tried both \texttt{``Instruct: Retrieve semantically similar text. Query:''} and \texttt{``Instruct: Retrieve semantically equivalent text. Query:''}, with minimal change in performance. We report the former, as it won with a slight margin. For \textsc{SNLI}, we experimented with entailment-related instructions with poor results, falling back to the former instruction. For \textsc{PropSearch}, we tested both \texttt{``Instruct: Retrieve passages that verify or contradict the given claim. Query: ''}, and \texttt{``Instruct: Retrieve passages that contain the given claim. Query: ''}, with the former slightly outperforming the latter.

\subsection{APE vs Sub-Sentence Encoder}
\label{apx:ape-vs-sse}
To further show the architectural gain of APE over previous methods, we train it using the same training data from \citet{chen-etal-2024-sub} and compare the results on the benchmarks (Table~\ref{tab:ape-vs-sse}). The training examples are roughly 1/3 of APE's training dataset.

\begin{table}[h]
    \centering
    \small
    \begin{tabularx}{\columnwidth}{lCCC}
    \toprule
    \textbf{Model} & \textbf{PAWS} & \textbf{SNLI} & \textbf{PropSearch} \\
    \midrule
    APE & \textbf{81.1} (\textbf{82.1}) & \underline{\textbf{84.1}} (\textbf{85.2}) & \textbf{96.0}  \\
    \midrule
    APE$\star$ & \underline{78.1} (\underline{78.2}) & \underline{\textbf{84.1}} (\underline{84.1}) & \underline{92.7}\vspace{5pt}\\
    SSE-T5 & 76.0 (76.4) & 80.7 (81.1) & 67.7  \\
    SSE-GTR & 75.8 (76.2) & 76.9 (76.9) & 73.3  \\
    \bottomrule
    \end{tabularx}
    \caption{APE performance (AUC, MRR) with different training datasets. The $\star$ indicates the APE model trained on SSE data.}
    \label{tab:ape-vs-sse}
\end{table}

\subsection{Additional Benchmarks}
\label{apx:additional-benchmarks}
While APE is not a general-purpose sentence representation model, as it is not trained to represent sentences holistically, we still test its performance on typical semantic textual similarity (STS) benchmarks from MTEB \citep{muennighoff2023mteb} -- namely \textsc{STS-B} and \textsc{SICK-R} -- as a diagnostic for catastrophic forgetting with respect to its teacher encoder. Results are shown in Table~\ref{tab:sts}.

\begin{table}[h]
    \centering
    \small
    \begin{tabularx}{\columnwidth}{lCC}
    \toprule
    \textbf{Model} & \textbf{STS-B} & \textbf{SICK-R} \\
    \midrule
    APE (HA) & 83.8 (\color{red}-3.0\color{black}) & 78.7 (\color{red}-1.1\color{black}) \\
    APE (MaxSim) & \textbf{84.9} (\color{red}-1.9\color{black}) & \textbf{78.8} (\color{red}-1.0\color{black}) \\
    APE (H2P) & 79.1 (\color{red}-7.7\color{black}) & 76.7 (\color{red}-3.3\color{black})\vspace{5pt} \\
    APE-discrete (MaxSim) & 79.9 (\color{red}-6.9\color{black}) & 74.8 (\color{red}-5.2\color{black}) \\\vspace{-5pt}\\
    SSE-T5 (MaxSim) & 80.1 (\color{red}-5.1\color{black}) & 76.1 (\color{red}-3.9\color{black}) \\
    SSE-GTR (MaxSim) & 79.2 (\color{red}-0.4\color{black}) & 73.2 (\color{blue}+1.7\color{black}) \\
    \bottomrule
    \end{tabularx}
    \caption{Results on the \textsc{STS-B} and \textsc{SICK-R} benchmarks. The reported metric is Spearman's rank correlation coefficient. The numbers in parentheses refer to the gap between each proposition-level model and its fixed-size teacher/backbone encoder.}
    \label{tab:sts}
\end{table}

First, we see how the best-performing scoring rule is MaxSim (Section~\ref{subsec:inf-and-score}), which is consistent with the STS task, as it is the scoring rule that measures overall textual similarity between two sentences the most, being both asymmetric and robust to diverging number of propositions.

Moreover, the performance of almost every proposition-level model decreases on STS tasks compared to the respective fixed-size backbone encoder. This is expected, as fixed-size sentence encoders are specifically trained to excel in such tasks, which require holistic sentence representation capabilities. Despite not being a general-purpose sentence encoder, ignoring inter-proposition relationships by design, APE still manages to achieve strong STS performance with minimal loss compare to its backbone encoder. The behavior of SSE models \cite{chen-etal-2024-sub} is less clear, as SSE-T5 shows steep degradation compared to its backbone encoder, while SSE-GTR actually improves the performance of its backbone encoder on \textsc{SICK-R}, albeit starting from a much lower score overall.

Interestingly, if we compare APE's performance to APE-discrete (the full gpt-oss-120b decoding plus BGE-small-en-v1.5 encoding process), we can see how APE improves significantly over its teacher pipeline ($+5.0$ Spearman's rank correlation points on \textsc{STS-B} and $+4.0$ on \textsc{SICK-R}), which provides further evidence that APE can generalize over the biases present in its training signal.

\subsection{Qualitative Analysis}
\label{apx:qualitative-analysis}

In this section, we qualitatively analyze (1) gpt-oss-120b's decomposition behavior in the presence of several linguistic phenomena, and (2) APE's behavior in the presence of the same phenomena.

\subsubsection{Temporality}
The intended decomposition behavior for training data generation is to discard the temporal relation (\textit{before, after, then, ...}) completely. Failed decompositions are very rare in this case, and they materialize non-atomic propositions that contain the temporal relation. Some examples:

\vspace{10pt}

\noindent \textbf{Sentence:} \textit{By that time, Jahangir had more or less reverted to tolerant policies of Akbar and after finding Hargobind innocent and harmless ordered his release.}

\noindent \textbf{Propositions:} \textit{[1] Jahangir had more or less reverted to tolerant policies of Akbar. [2] Jahangir found Hargobind innocent. [3] Jahangir found Hargobind harmless.[4] Jahangir ordered the release of Hargobind.}

\noindent \textbf{Note:} Good decomposition, the temporal relation is discarded.

\vspace{10pt}

\noindent \textbf{Sentence:} \textit{On 9 February, as "Tarleton" was leaving Port-au-Prince, presumably having taken refuge there after her previous encounter with the British brig, she encountered a British frigate and a brig.}

\noindent \textbf{Propositions:} \textit{[1] The date was 9 February. [2] Tarleton was leaving Port-au-Prince. [3] Tarleton had previously encountered a British brig. \textbf{[4] Tarleton had presumably taken refuge in Port-au-Prince after that encounter.} [5] Tarleton encountered a British frigate. [6] Tarleton encountered a brig.}

\noindent \textbf{Note:} Bad decomposition, [4] is not atomic; many propositions are repeated.

\vspace{10pt}

Concerning APE's behavior, the presence of complex temporal relations in the source sentence occasionally leads to unclear interpretation of some atomic embeddings.

\subsubsection{Causality/Conditionality}
The intended decomposition behavior for training data generation is to extract the cause/condition and consequence as isolated atomic propositions. The most common failure mode (still rare) is to include both in the same proposition. Some examples:

\vspace{10pt}

\noindent \textbf{Sentence:} \textit{The people of Sili rely on subsistance agriculture for their livelihood, and because it is located away from the sea, fishing has minimal impact on the village economy.}

\noindent \textbf{Propositions:} \textit{[1] The people of Sili rely on subsistence agriculture for their livelihood. [2] Sili is located away from the sea. [3] Fishing has minimal impact on Sili's economy.}

\noindent \textbf{Note:} Good decomposition, cause and effect are isolated propositions.

\vspace{10pt}

\noindent \textbf{Sentence:} \textit{On occasion, when the winner does not qualify (due to age) for either contest, a runner-up is sent, traditionally the winner selected in the previous year to the Miss Universe pageant.}

\noindent \textbf{Propositions:} \textit{[1] The winner sometimes does not qualify for either contest due to age. \textbf{[2] If the winner does not qualify for either contest due to age, a runner‑up is sent.} [3] The runner-up that is sent is traditionally the winner selected in the previous year to the Miss Universe pageant.  [4] The winner selected in the previous year to the Miss Universe pageant is traditionally sent as a runner‑up.}

\noindent \textbf{Note:} Bad decomposition, condition and consequence are merged. Propositions are not atomic and repeated.

\vspace{10pt}

Concerning APE's behavior, especially on longer sentences, it might merge cause/condition and consequence into the same embedding.

\subsubsection{Non-Entailment}

Some propositions, taken in isolation, might not be entailed from their source sentence. If such propositions are not verifiable looking at the rest of the sentence, the intended behavior for training data generation is to retain the uncertainty in the phrasing of the proposition. The most common failure mode is to extract such propositions as certain facts. The NLI filtering we apply to remove hallucinated training instances mostly solves this issue. Some examples:

\vspace{10pt}

\noindent \textbf{Sentence:} \textit{St. Peter's and St. Paul's, is a church situated in Kolenchery believed to have established in Seventh Century.}

\noindent \textbf{Propositions:} \textit{[1] St. Peter's and St. Paul's is a church. [2] St. Peter's and St. Paul's is situated in Kolenchery. [3] St. Peter's and St. Paul's is believed to have been established in the Seventh Century.}

\noindent \textbf{Note:} Good decomposition, uncertainty is kept (``is \textit{believed} to have been established...'').

\vspace{10pt}

\noindent \textbf{Sentence:} \textit{Anna hides in a closet, and Ben attempts to send Janine away who then makes a heartfelt plea to save their marriage, and there are indications she succeeds in seducing him.}

\noindent \textbf{Propositions:} \textit{[1] Anna hides in a closet. [2] Ben attempts to send Janine away. [3] Janine makes a heartfelt plea to save their marriage. [4] There are indications that Janine succeeds in seducing Ben. \textbf{[5] Janine succeeds in seducing Ben.}}

\noindent \textbf{Note:} Bad decomposition, the uncertain proposition is reported as a certain fact [5] (in addition to being reported correctly [4]).

\vspace{10pt}

APE's behavior is particularly interesting in such cases. To analyze it, we can exploit examples from the held-out set.

\paragraph{Example A} \textit{The British were confused by the papers wrapped around the declaration, which they thought were a secret cypher.}

\vspace{5pt}

\noindent Here, gpt-oss-120b oversplits the sentence as:
\begin{itemize}
    \item[1)] \textit{The British were confused by the papers wrapped around the declaration}
    \item[2)] \textit{The papers were wrapped around the declaration}
    \item[3)] \textit{The British thought the papers wrapped around the declaration were a secret cypher}
    \item[4)] \textit{The British thought the papers were a secret cypher}
\end{itemize}
If we encode the same sentence with APE, we succesfully obtain 2 atomic embeddings. Applying proposition seeding:
\begin{itemize}
    \item \textbf{Seed:} \textit{The British were confused by the papers wrapped around the declaration} $\rightarrow$ $0.99$ similarity with Atom 2, $0.78$ with Atom 1.
    \item \textbf{Seed:} \textit{The British thought the papers wrapped around the declaration were a secret cypher} $\rightarrow$ $0.96$ similarity with Atom 1, $0.85$ with Atom 2.
\end{itemize}
If we instead remove the uncertainty from the latter seed:
\begin{itemize}
    \item \textbf{Seed:} \textit{The papers wrapped around the declaration were a secret cypher.} $\rightarrow$ $0.92 \ (-0.042)$ similarity with Atom 1, $0.79$ with Atom 2.
\end{itemize}
Here, APE actually corrects gpt-oss-120b's oversplitting, in addition to being consistent with the hypothetical representation of the uncertain proposition.

\paragraph{Example B} \textit{On 10 January 2008, the signing was made permanent, for an undisclosed fee, believed to be £1 million.}

\vspace{5pt}

\noindent This is correctly split by gpt-oss-120b as:
\begin{itemize}
    \item[1)] \textit{The signing was made permanent on 10 January 2008}
    \item[2)] \textit{The fee for the signing was undisclosed}
    \item[3)] \textit{The fee for the signing was believed to be £1 million}
\end{itemize}
If we encode this sentence with APE, we correctly obtain 3 atomic embeddings. Again, we apply proposition seeding to interpret them:
\begin{itemize}
    \item \textbf{Seed:} \textit{The signing was made permanent on 10 January 2008} $\rightarrow$ $0.98$ similarity with Atom 1, around $0.68$ similarity with other atoms $(0.65, 0.71)$.
    \item \textbf{Seed:} \textit{The fee for the signing was undisclosed} $\rightarrow$ $0.97$ similarity with Atom 3, around $0.73$ similarity with other atoms ($0.66, 0.79$).
    \item \textbf{Seed:} \textit{The fee for the signing was believed to be £1 million} $\rightarrow$ $0.95$ similarity with Atom 2, around $0.76$ similarity with other atoms $(0.65, 0.87)$.
\end{itemize}
If we remove the uncertainty from the last seed:
\begin{itemize}
    \item \textbf{Seed:} \textit{The fee for the signing was £1 million} $\rightarrow$ $0.93 \ (-0.022)$ similarity with Atom 2, around $0.76$ similarity with other atoms $(0.65, 0.86)$.
\end{itemize}
A small difference, but if we compare \textit{``The fee for the signing was believed to be £1 million''} and \textit{``The fee for the signing was £1 million''} with the teacher encoder (BGE-small-en-v1.5), we get $0.983$ cosine similarity, thus what we find is consistent with the teacher's latent space.

\subsection{Licensing and Intended Use}
\label{apx:licensing}
\paragraph{Existing artifacts} All artifacts used in this work are employed in a manner consistent with their licenses and intended use. Our training data is derived from WikiSplit \citep{botha-etal-2018-learning}, released by Google under the CC-BY-SA 4.0 license, which permits derivative works under share-alike terms. Among the baseline models we evaluate, BGE \citep{bge_embedding}, GTE \citep{li2023towards}, and Qwen3-Embedding \citep{zhang2025qwen3} are released under permissive open-source licenses (MIT for BGE and GTE, Apache 2.0 for Qwen3-Embedding), and EmbeddingGemma \citep{vera2025embeddinggemma} is released under the Gemma Terms of Use, which permits research and responsible use; our use of all four for benchmarking is within their intended scope. The Sub-Sentence Encoder \citep{chen-etal-2024-sub} is a publicly released research artifact, used here for research comparison consistent with its intended use. Training-set annotations were generated with gpt-oss-120b \citep{openai2025gptoss120bgptoss20bmodel}, released under Apache 2.0. The \textsc{PropSearch} benchmark annotations were generated with Claude Sonnet 4.6 \citep{anthropic_claude_sonnet_46_2026}; these outputs are used solely to construct an evaluation benchmark, consistent with Anthropic's usage terms, and are not used as training data. In particular, APE itself is trained only on the gpt-oss-120b-annotated WikiSplit data and never on Claude-generated outputs.

\paragraph{Created artifacts} We release two artifacts: the APE model (with its proposition-decomposed training set) and the \textsc{PropSearch} benchmark. Both are intended for research use only. The APE training data is an LLM-decomposed derivative of WikiSplit and therefore inherits WikiSplit's CC-BY-SA 4.0 share-alike conditions; we release it under the same license. \textsc{PropSearch} is constructed from publicly available sources: arXiv abstracts \cite{clement2019arxiv}, released under a CC0-1.0 public-domain dedication. We release \textsc{PropSearch} for research use only. Its source sentences are drawn from scientific paper abstracts, released under a CC0-1.0 public-domain dedication, and contain no personal or sensitive information beyond standard scholarly text. As derivatives of data accessed and produced for research purposes, neither \textsc{PropSearch} nor the APE model is intended for deployment outside research contexts.

\end{document}